\documentclass[conference]{IEEEtran}
\IEEEoverridecommandlockouts

\usepackage{cite}
\usepackage{amsmath,amssymb}
\usepackage{graphicx}
\usepackage{booktabs}
\usepackage[linesnumbered,ruled,vlined,commentsnumbered]{algorithm2e}
\usepackage{multirow}
\usepackage{xcolor}
\usepackage{tikz}
\usetikzlibrary{positioning,arrows.meta,fit,calc}
\usepackage{pgfplots}
\usepackage{pgfplotstable}
\usepgfplotslibrary{groupplots}
\pgfplotsset{compat=1.17}
\usepackage[hidelinks]{hyperref}
\usepackage{url}

\definecolor{amdred}{HTML}{ED1C24}
\definecolor{nvdark}{HTML}{3F6B00}
\newcommand{\tenkai}{\textsf{tenkai}}

\SetCommentSty{algcomment}
\SetKwInput{Procedure}{procedure}
\SetKwInput{TuningParam}{tuning param}
\SetKw{Continue}{continue}

\begin{document}

\title{\tenkai{}: Throughput-Oriented Batched Sampling-Based
Motion Planning on GPUs}

\author{Hirokazu Ishida%
\thanks{H. Ishida is with The University of Tokyo, 7-3-1 Hongo, Bunkyo-ku,
113-8656 Tokyo, Japan. E-mail: \texttt{h-ishida@jsk.imi.i.u-tokyo.ac.jp}}}

\maketitle

\begin{abstract}
Task and motion planning (TAMP), dataset generation and parallel simulation
all benefit from high motion planning throughput. This technical report presents
\tenkai{}, an open-source sampling-based motion planner (SBMP) that solves large batches of
problems on a single GPU, currently with RRT-Connect. \tenkai{} compiles a robot model into robot-specific GPU kernels and assigns one warp to each problem, with warps taking
problems from a shared queue. For example, on simple Panda problems, an RTX~5090
solves 5.76 million problems per second, about 385$\times$ the throughput of
single-threaded VAMP. Code:
\url{https://github.com/HiroIshida/tenkai}.
\end{abstract}

\section{Introduction}

Sampling-based planners such as RRT-Connect~\cite{kuffner2000rrtconnect} are
widely used to plan collision-free motions for robot manipulators.
VAMP~\cite{thomason2024vamp} solves typical manipulation problems in
microseconds by vectorizing forward kinematics and sphere-based collision
checks with CPU SIMD instructions.

In applications such as large-scale data generation, however, \emph{throughput}
(solves per second) can matter more than \emph{single-query latency}.
GPUs offer far more parallelism than CPUs, making them well suited to large
batches of independent queries. The original motivation for \tenkai{}, our
high-throughput GPU motion planner, came from our work on
CoverLib~\cite{ishida2025coverlib}. We had to solve many planning problems
to build a library of paths and generate training data for neural classifiers
that predict which paths can be adapted to new problems. Even with two
80-core Arm servers, we budgeted about two days per library in several
experiments. In Section~VIII (``Future Work'') of that paper, we noted that
batching these queries on a GPU might reduce this cost. With \tenkai{}, we
explore this idea using RRT-Connect.

The need for large-scale path generation extends beyond learning-based
motion planners such as CoverLib. For example, RoboTwin~2.0~\cite{chen2026robotwin}
uses motion planning to generate demonstrations for vision--language--action
models. TAMP is also a natural fit for \tenkai{} because it often requires
solving many path planning subproblems.

\begin{figure}[!t]
\centering
\definecolor{vampgray}{HTML}{8A8F98}
\definecolor{nvlight}{HTML}{76B900}
\definecolor{logmajor}{HTML}{8C8C8C}
\definecolor{logminor}{HTML}{D6D6D6}

\newcommand{\benchkey}[3]{%
  \textcolor{#1}{\rule[-1pt]{10pt}{6pt}}\,%
  \begin{tabular}{@{}l@{}}#2\\#3\end{tabular}}
{\footnotesize
\benchkey{vampgray}{VAMP (1 thread)}{Ryzen 9 9900X}\hfill
\benchkey{amdred}{\textbf{\tenkai{}}}{RX 9070 XT}\hfill
\benchkey{nvlight}{\textbf{\tenkai{}}}{RTX 4090}\hfill
\benchkey{nvdark}{\textbf{\tenkai{}}}{RTX 5090}\par}

\pgfplotsset{
  throughput/.style={
    scale only axis, width=\columnwidth-88pt, y=10pt,
    xmin=100, xmax=1e7, enlarge x limits=false,
    xtickten={2,3,4,5,6,7}, xticklabels={100,1k,10k,100k,1M,10M},
    xmajorgrids, xminorgrids,
    major grid style={solid, logmajor, line width=0.6pt},
    minor grid style={solid, logminor, line width=0.35pt},
    axis x line*=bottom, axis y line*=left,
    ytick style={draw=none}, tick align=outside,
    tick label style={font=\footnotesize},
    yticklabel style={align=right, text width=42pt},
    xlabel={Successful solves per second (\textbf{log scale})},
    xlabel style={font=\footnotesize},
    clip=false,
  }}

\newcommand{\benchheading}[1]{%
  \par\medskip
  \makebox[\columnwidth]{\small\bfseries #1\hfill\footnotesize vs.\ VAMP}\par
  \smallskip}
\newcommand{\benchbar}[5]{%
  \fill[#1] ([yshift=-4.25pt]axis cs:100,#3) rectangle
            ([yshift=4.25pt]axis cs:#4,#3);
  \node[anchor=east, font=\footnotesize, text=#2, text height=5.3pt, text depth=0pt] at (axis cs:#4,#3)
    {\pgfmathprintnumber[fixed, precision=0, 1000 sep={\mathord{,}}]{#4}};
  \node[anchor=east, font=\footnotesize, xshift=34pt, text height=5.3pt, text depth=0pt] at (axis cs:1e7,#3)
    {#5$\times$};}

\benchheading{(a) Diverse scenes (1,024 problems per set)}
\begin{tikzpicture}
\begin{semilogxaxis}[throughput, ymin=0.3, ymax=9.7,
  ytick={7.5,2.5}, yticklabels={Fetch,Panda}]
\benchbar{vampgray}{black}{9}{9905}{1}
\benchbar{amdred}{white}{8}{925835}{93.5}
\benchbar{nvlight}{black}{7}{457837}{46.2}
\benchbar{nvdark}{white}{6}{987737}{99.7}

\benchbar{vampgray}{black}{4}{14973}{1}
\benchbar{amdred}{white}{3}{3129520}{209.0}
\benchbar{nvlight}{black}{2}{3525089}{235.4}
\benchbar{nvdark}{white}{1}{5758834}{384.6}
\end{semilogxaxis}
\end{tikzpicture}

\benchheading{(b) Single problem (different seeds)}
\begin{tikzpicture}
\begin{semilogxaxis}[throughput, ymin=0.3, ymax=14.7,
  ytick={12.5,7.5,2.5},
  yticklabels={Panda\\dual bars,Panda\\dual bars\\with ceiling,Fetch\\table}]
\benchbar{vampgray}{black}{14}{3572}{1}
\benchbar{amdred}{white}{13}{933756}{261.4}
\benchbar{nvlight}{black}{12}{942561}{263.9}
\benchbar{nvdark}{white}{11}{1655275}{463.4}

\benchbar{vampgray}{black}{9}{699}{1}
\benchbar{amdred}{white}{8}{170531}{244.0}
\benchbar{nvlight}{black}{7}{135720}{194.2}
\benchbar{nvdark}{white}{6}{273935}{391.9}

\benchbar{vampgray}{black}{4}{1906}{1}
\benchbar{amdred}{white}{3}{294517}{154.5}
\benchbar{nvlight}{black}{2}{316505}{166.0}
\benchbar{nvdark}{white}{1}{580039}{304.3}
\end{semilogxaxis}
\end{tikzpicture}
\caption{RRT-Connect throughput (median of three batches). The right column
shows throughput relative to single-threaded VAMP.}
\label{fig:speedup}
\end{figure}
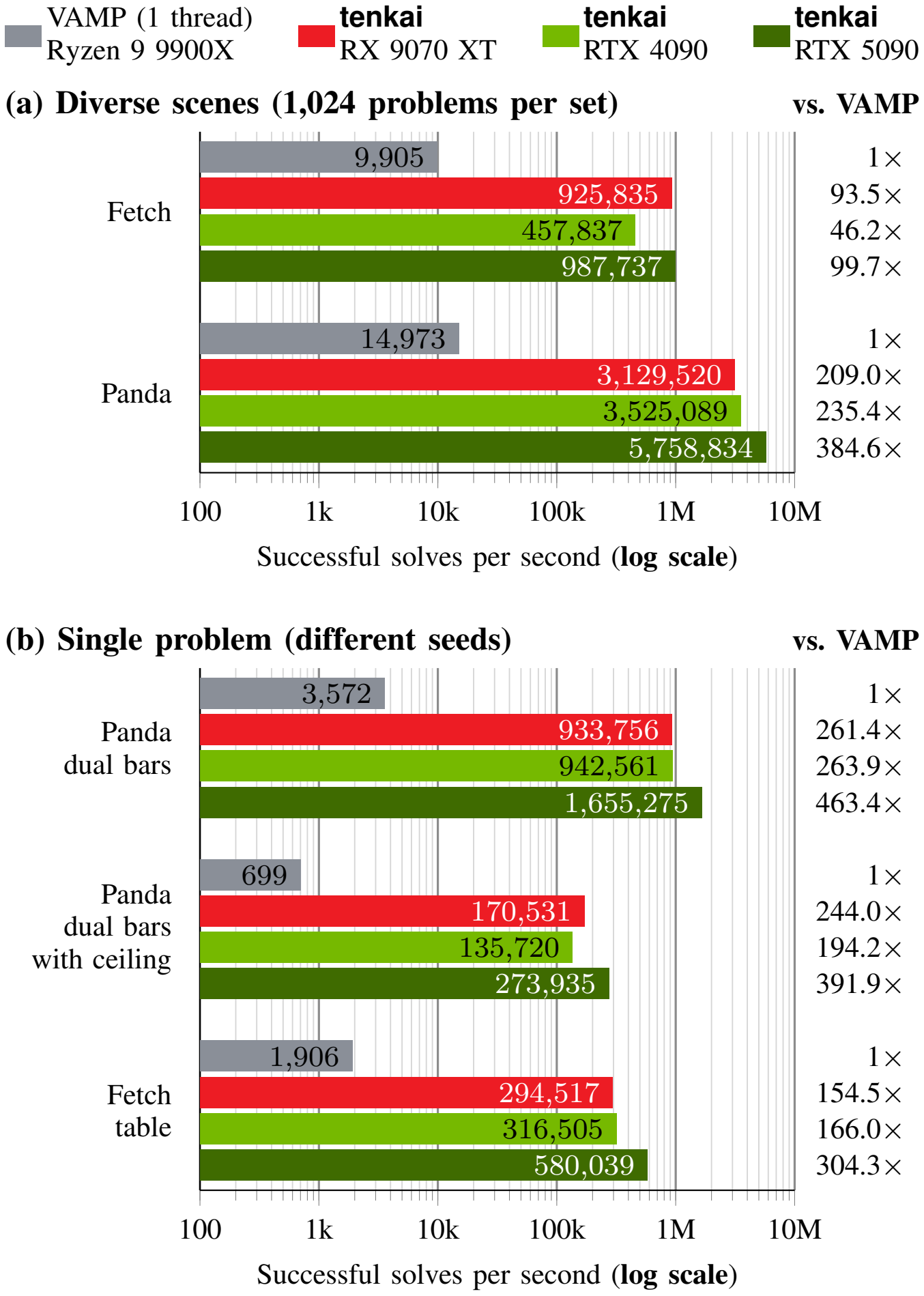

By parallelizing across queries, \tenkai{} leaves the irregular control flow
of RRT-Connect unchanged. Each GPU warp takes a problem from a shared queue
and runs a complete sequential search. Its 32 lanes cooperate on
nearest-neighbor search and edge validation. To reduce register pressure,
\tenkai{} generates robot-specific collision code that recomputes sphere
centers as needed. Across five problem sets and three consumer GPUs,
\tenkai{} achieves 46--463$\times$ the throughput of single-threaded VAMP
(Fig.~\ref{fig:speedup}).

\section{Related Work}

\textbf{Vectorized CPU planning and code generation.} VAMP~\cite{thomason2024vamp}
approximates the robot by spheres and uses a tracing compiler to generate
robot-specific forward-kinematics and collision-checking code, which lets a CPU
plan in microseconds; it also checks several configurations along an edge at
once in SIMD lanes. \tenkai{} builds directly on these two ideas: its
robot-specific code generation (Section~\ref{sec:overview}) and its parallel
edge validation, with the lanes of a warp in place of SIMD lanes, both come
from VAMP. VAMP stores sphere centers for subsequent collision checks.
To limit register pressure on the GPU, \tenkai{} recomputes them as needed.

\textbf{GPU motion planning.} Early work parallelized collision checking within a
single planner on the GPU~\cite{pan2012gpu,bialkowski2011massively}.
cuRobo~\cite{sundaralingam2023curobo} runs trajectory optimization in parallel
from multiple seeds, including paths from a geometric planner.
GTMP~\cite{le2025gtmp} reformulates sampling-based
planning as tensor operations on a random multipartite graph, which batches
naturally on GPUs. pRRTC~\cite{huang2026prrtc}
parallelizes RRT-Connect on the GPU to reduce the latency and variance of a
\emph{single} query, using many threads to grow the trees of one problem. \tenkai{}
makes the opposite choice: each warp runs a complete, sequential RRT-Connect, and
parallelism comes from solving many problems at once. Unlike GTMP, it keeps the
classical planner unchanged.

\section{Method}
\label{sec:method}

\subsection{System overview}
\label{sec:overview}

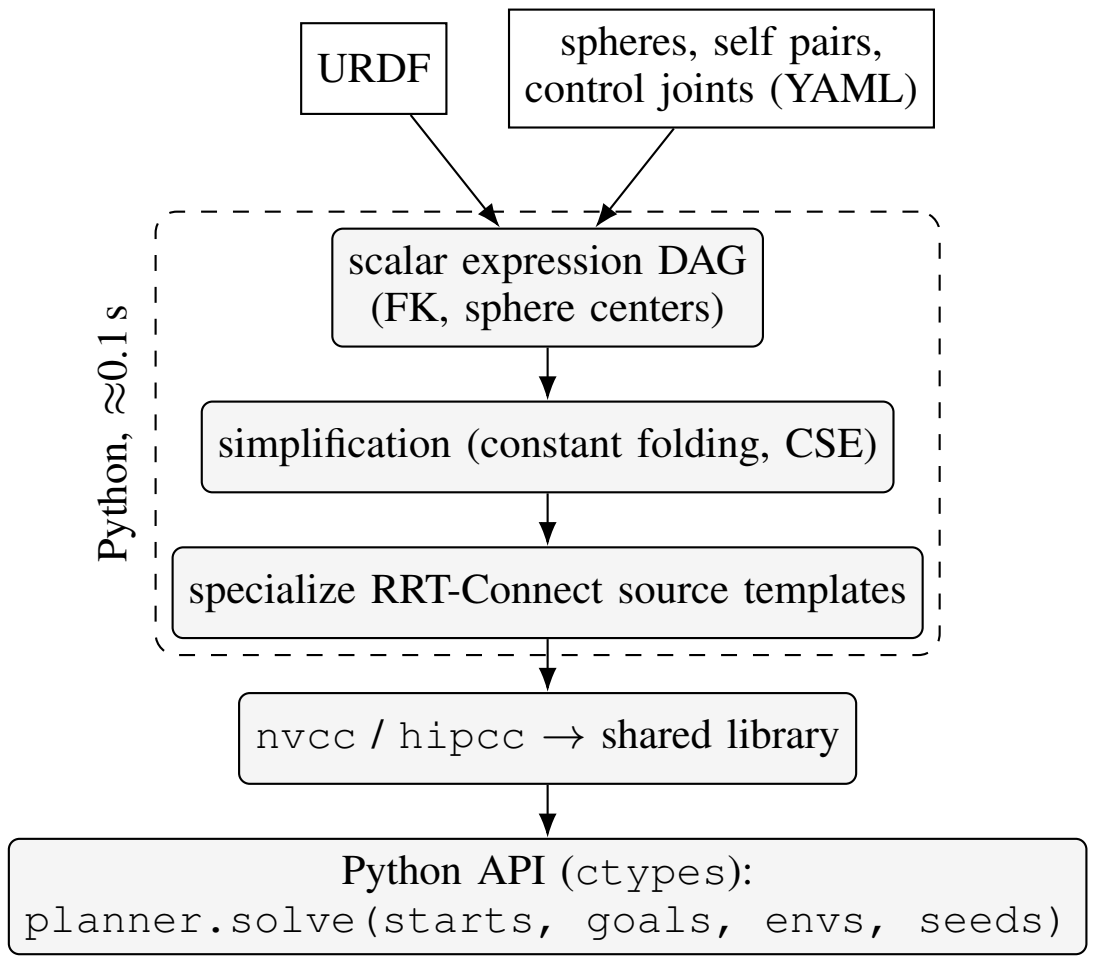
\begin{figure}[t]
\centering
\begin{tikzpicture}[
  font=\footnotesize,
  box/.style={draw, rounded corners=2pt, align=center, minimum height=6mm,
              inner sep=3pt, fill=gray!8},
  io/.style={draw, align=center, minimum height=6mm, inner sep=3pt},
  arr/.style={-{Latex[length=1.6mm]}},
  node distance=3.5mm and 4mm]
  \node[io] (urdf) {URDF};
  \node[io, right=of urdf] (yaml) {spheres, self pairs,\\control joints (YAML)};
  \node[box, below=7mm of $(urdf.south)!0.5!(yaml.south)$, anchor=north] (dag) {scalar expression DAG\\(FK, sphere centers)};
  \node[box, below=of dag] (opt) {simplification (constant folding, CSE)};
  \node[box, below=of opt] (emit) {specialize RRT-Connect source templates};
  \node[box, below=of emit] (cc) {\texttt{nvcc} / \texttt{hipcc} $\rightarrow$ shared library};
  \node[box, below=of cc] (py) {Python API (\texttt{ctypes}):\\ \texttt{planner.solve(starts, goals, envs, seeds)}};
  \draw[arr] (urdf) -- (dag);
  \draw[arr] (yaml) -- (dag);
  \draw[arr] (dag) -- (opt);
  \draw[arr] (opt) -- (emit);
  \draw[arr] (emit) -- (cc);
  \draw[arr] (cc) -- (py);
  \node[draw, dashed, rounded corners, inner sep=3pt, fit=(dag)(opt)(emit),
        label={[rotate=90, anchor=south]left:{Python, $\approx$0.1\,s}}] {};
\end{tikzpicture}
\caption{Build pipeline. \tenkai{} caches the shared library per robot and GPU
target. Compilation with \texttt{hipcc} takes 4--9\,s on a Ryzen~9~9900X.}
\label{fig:pipeline}
\end{figure}

\tenkai{} builds a robot-specific planner from a URDF and a YAML file
specifying collision spheres, self-collision pairs, and control joints
(Fig.~\ref{fig:pipeline}). At run time, the Python API accepts batches of
queries, each with start and goal configurations, an environment index,
and a random seed.

With the robot parameters fixed, \tenkai{} symbolically expands forward
kinematics (FK) into a scalar expression DAG mapping joint values to sphere
centers, including those of per-link bounding spheres for broad-phase culling.
After constant folding and common-subexpression elimination, the Python
generator traverses the DAG in topological order, emitting one \texttt{float}
assignment per required node. It inserts the resulting collision-checking
device functions, planning dimension, and control joint indices into
handwritten CUDA source templates for RRT-Connect. The search kernel calls
these functions directly during edge validation. We compile the planner into
a shared library with \texttt{nvcc} (NVIDIA) or \texttt{hipcc} (AMD wave32).

\subsection{Batched RRT-Connect on the GPU}
\label{sec:planner}

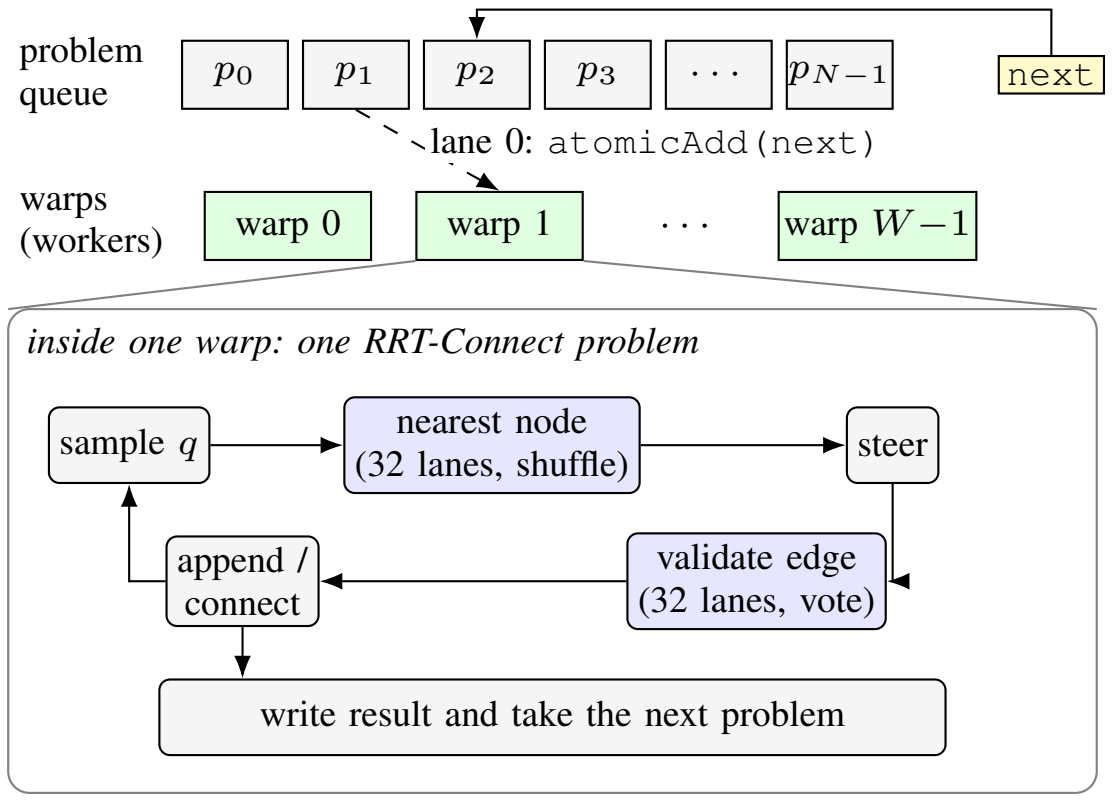
\begin{figure}[t]
\centering
\begin{tikzpicture}[
  font=\scriptsize,
  arr/.style={-{Latex[length=1.5mm]}},
  q/.style={draw, minimum width=7mm, minimum height=4.5mm, inner sep=0pt, fill=gray!8},
  warp/.style={draw, minimum width=11mm, minimum height=4.5mm, inner sep=1pt, fill=green!12},
  stage/.style={draw, rounded corners=2pt, align=center, inner sep=2pt, fill=gray!8,
               minimum height=5mm},
  lanes/.style={stage, fill=blue!10}]
  \node[anchor=west, align=left] at (0,0) {problem\\queue};
  \foreach \i/\t in {0/$p_0$,1/$p_1$,2/$p_2$,3/$p_3$,4/$\cdots$,5/$p_{N-1}$}
    \node[q] (q\i) at (1.55+\i*0.8, 0) {\t};
  \node[draw, fill=yellow!25, inner sep=1.5pt] (ctr) at (6.95,0) {\texttt{next}};
  \draw[arr] (ctr.north) |- ++(0,0.3) -| (q2.north);
  \node[anchor=west, align=left] at (0,-1.0) {warps\\(workers)};
  \node[warp] (w0) at (1.9,-1.0) {warp 0};
  \node[warp] (w1) at (3.3,-1.0) {warp 1};
  \node at (4.55,-1.0) {$\cdots$};
  \node[warp] (wk) at (5.8,-1.0) {warp $W{-}1$};
  \draw[arr, dashed] (q1.south) -- node[right=2pt, pos=0.4, fill=white, inner sep=1pt]{lane 0: \texttt{atomicAdd(next)}} (w1.north);
  \draw[gray] (w1.south west) -- (0.05,-1.55);
  \draw[gray] (w1.south east) -- (7.25,-1.55);
  \draw[gray, rounded corners] (0.05,-1.55) rectangle (7.25,-4.75);
  \node[anchor=north west, font=\scriptsize\itshape] at (0.05,-1.55) {inside one warp: one RRT-Connect problem};
  \node[stage] (s1) at (0.85,-2.45) {sample $q$};
  \node[lanes] (s2) at (3.25,-2.45) {nearest node\\(32 lanes, shuffle)};
  \node[stage] (s3) at (5.9,-2.45) {steer};
  \node[lanes] (s4) at (5.0,-3.35) {validate edge\\(32 lanes, vote)};
  \node[stage] (s5) at (1.6,-3.35) {append /\\connect};
  \draw[arr] (s1) -- (s2);
  \draw[arr] (s2) -- (s3);
  \draw[arr] (s3) |- (s4);
  \draw[arr] (s4) -- (s5);
  \draw[arr] (s5) -| (s1);
  \node[stage, minimum width=5.2cm] (done) at (3.65,-4.25) {write result and take the next problem};
  \draw[arr] (s5.south) -- (s5.south |- done.north);
\end{tikzpicture}
\caption{Execution model. Each warp repeatedly takes a problem from the shared
queue, runs RRT-Connect, and writes the result. Lane~0 updates the search
state. Blue boxes mark the steps that use warp shuffles and votes.}
\label{fig:exec}
\end{figure}

Figure~\ref{fig:exec} shows the two levels of parallelism: across problems, and
across the 32 lanes of a warp within one problem.

\textbf{Across problems.} The search kernel is launched once per batch with
$W$ \emph{workers}, one per warp, packed four to a 128-thread block; $W$ is a
user parameter (8,192 in our experiments) and bounds device memory,
since each worker owns storage for its trees. Workers are persistent: lane~0
takes the next problem index from a global counter with one atomic increment,
the warp solves that problem, writes the result, and takes the next one until
the queue is empty. Workers synchronize only within their own warp. Because
RRT-Connect run times are heavy-tailed, a static assignment would leave most of
the GPU idle while a few long searches finish; the queue avoids this.

\textbf{Within a problem.} Each warp runs sequential RRT-Connect.
Our GPU implementation adopts algorithmic techniques used in
VAMP~\cite{thomason2024vamp}, including its tree-balancing rule.
Lane~0 owns the control state in shared memory and performs the serial bookkeeping: tree
switching, steering, appending nodes and extracting the path. The steps whose
cost grows with the problem are spread over all 32 lanes:
\begin{itemize}
  \item \emph{Sampling}: lane $d$ draws the $d$-th joint coordinate.
  \item For \emph{nearest-neighbor search}, each lane scans a strided subset
        of nodes and keeps its closest candidate. A warp-level shuffle
        reduction selects the nearest node. During the connect phase, the
        target remains fixed, so \tenkai{} caches the best candidate and
        scans only newly added nodes.
  \item During \emph{edge validation}, the warp checks up to 32 interpolated
        configurations at a time. Each lane runs the generated collision
        code on one configuration.
        To limit synchronization, the warp votes after every two links
        or self-collision link pairs and stops validating the edge if
        any lane reports a collision.
\end{itemize}

\begin{figure*}[!t]
\centering
\newcommand{\problemview}[2]{%
  \begin{minipage}{0.194\textwidth}
    \centering
    \includegraphics[width=\linewidth]{figures/#1.png}\par
    \footnotesize #2
  \end{minipage}}
\problemview{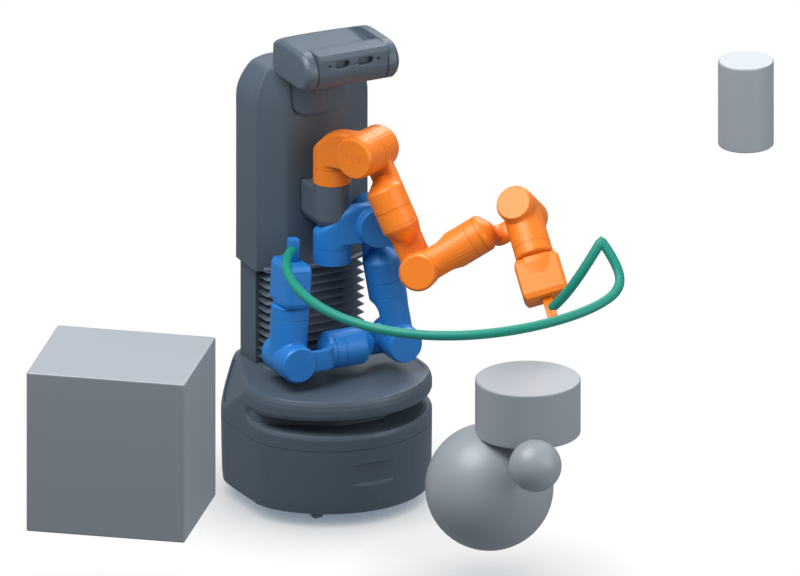}{(a) Fetch}\hfill
\problemview{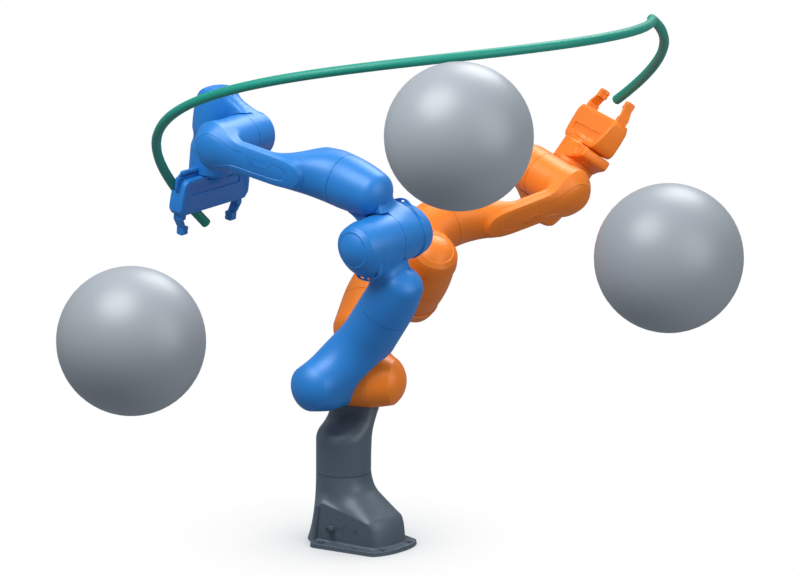}{(b) Panda spheres}\hfill
\problemview{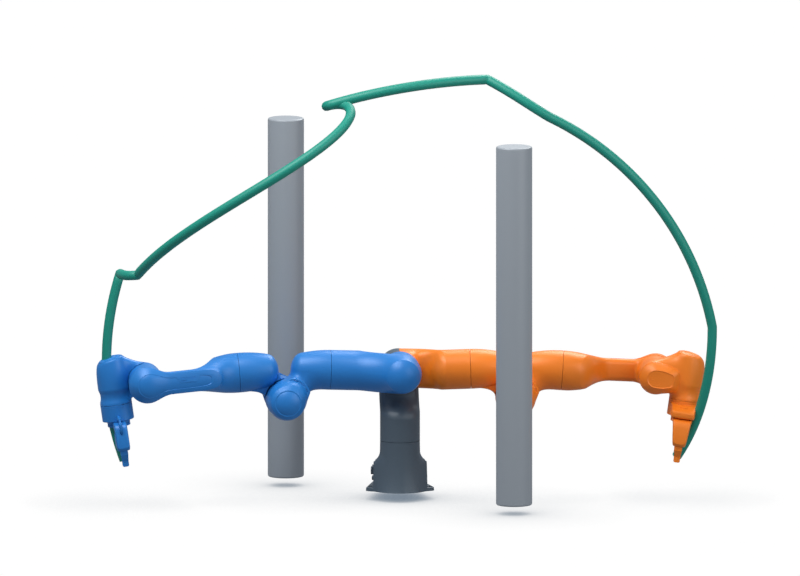}{(c) Dual bars}\hfill
\problemview{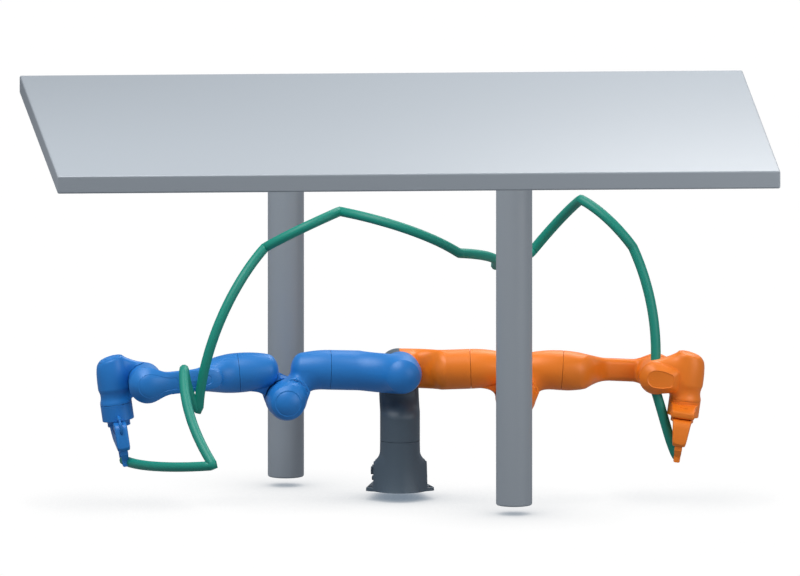}{(d) Dual bars with ceiling}\hfill
\problemview{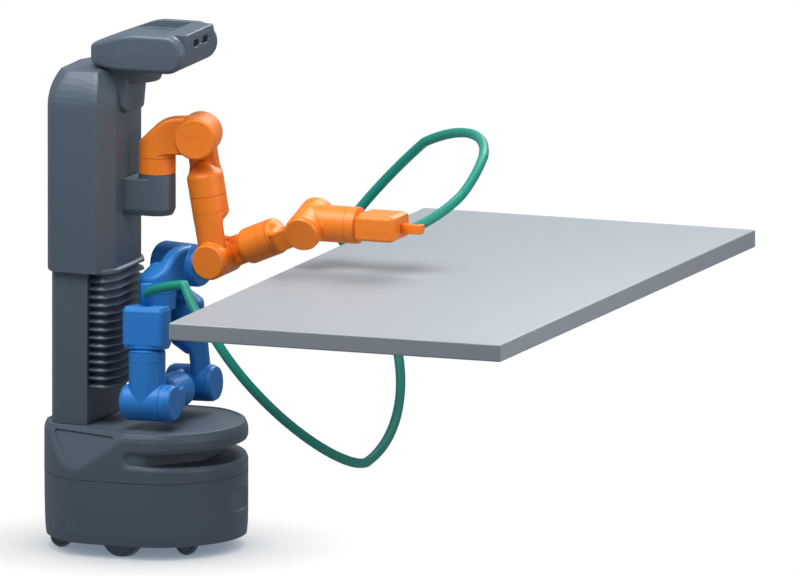}{(e) Fetch table}
\caption{One example per problem set. Blue and orange show the start and goal
arm configurations. Green curves trace the gripper paths found by \tenkai{}.}
\label{fig:problems}
\end{figure*}

\subsection{Autotuning the search kernel}
\label{sec:autotuning}

Search throughput depends on how many warps reside on the GPU at once.
More resident warps help hide memory latency because one warp can run
while another waits. However, they share a fixed register file, so
raising their number can leave fewer registers per thread and force the
compiler to spill values to memory. We control this trade-off through
the \emph{minimum occupancy target}, the second argument of
\texttt{\_\_launch\_bounds\_\_} in CUDA and HIP. It is measured in
resident blocks per multiprocessor on NVIDIA GPUs and resident warps
per execution unit on AMD GPUs.

We expected the best target to depend on the GPU, the robot and the
obstacles, because they affect register use and memory access.
\tenkai{} therefore selects the target by benchmarking synthetic
problems on the user's GPU.

The tuner runs at planner creation, when the robot and environments are
known but no queries have arrived, so it cannot measure the distribution
of search rounds per query. Even if we knew it, synthetic problems could
not easily reproduce it. Instead, we try to reproduce how the search
divides its time among FK, self-collision checks and external collision
checks, which dominate the computation in our workloads. We hypothesize
that this split is easier to reproduce than the number of rounds and
more useful for predicting the fastest kernel. The cost of FK and
self-collision checks depends mainly on the robot, and that of external
checks also on the obstacles. The tuner therefore uses only the robot
model $R$ and the number $N_{et}$ of type-$t$ obstacles in
environment $e$.

For each synthetic problem, Algorithm~\ref{alg:synthetic} first chooses
the number of obstacles per type. If all counts are below 16, it uses
one per type present. Otherwise, it rounds each type's maximum count up
to a power of two. It then samples a straight path free of self- and
ground collisions and places one obstacle of each type on it, so the
search must find a detour. Any others are placed nearby without blocking
the path. Obstacles are axis-aligned cubes, spheres or vertical
cylinders, each 20\,cm wide and tall.

\begin{algorithm}[!ht]
\caption{Generate a synthetic planning problem. $Q(u)$ is the path
sample nearest to $(1-u)q_s+u q_g$, and $c_j(q)$ is the center of robot
sphere $j$ at $q$.}
\label{alg:synthetic}
\small
\DontPrintSemicolon
\SetInd{0.1em}{1em}
\Procedure{$\mathrm{generateProblem}(R,N)$}
\TuningParam{obstacle count threshold $\tau=16$}
\tcp{Choose obstacle types and counts}
$M_t \gets \max_e N_{et}$ for each type $t$\;
$(t_1,\ldots,t_m) \gets [t \mid M_t > 0]$\;
\lIf{$m=0$}{\KwRet $\mathit{nil}$}
\lIf{$\max_t M_t < \tau$}{$n_i \gets 1$ for all $i$}
\lElse{$n_i \gets 2^{\lceil \log_2 M_{t_i} \rceil}$ for all $i$}
\While{sampling attempts remain}{
  \tcp{Sample a collision-free straight path}
  $q_s,q_g \sim \mathrm{Uniform}(\mathrm{jointLimits}(R))$\;
  $Q \gets \mathrm{interpolate}(q_s,q_g)$\;
  \If{$Q$ has a self- or ground collision}{
    \Continue\;
  }
  \tcp{Place one blocker per obstacle type}
  \For{$i=1,\ldots,m$}{
    $q \gets Q(i/(m+1))$\;
    $j^* \gets \arg\max_j \min_{r\in\{q_s,q_g\}} \|c_j(q)-c_j(r)\|_2$\;
    $b_i \gets \mathrm{placeObstacle}(t_i,c_{j^*}(q))$\;
  }
  \If{any $b_i$ misses $Q$ or blocks $q_s$ or $q_g$}{
    \Continue\;
  }
  \tcp{Keep additional obstacles clear of $Q$}
  \For{$i=1,\ldots,m$}{
    $C_i \gets \mathrm{sampleNearby}(b_i,n_i-1,Q)$\;
    \lIf{$C_i=\mathit{nil}$}{\KwRet $\mathit{nil}$}
  }
  \KwRet $q_s,q_g,\bigcup_{i=1}^m(\{b_i\}\cup C_i)$\;
}
\KwRet $\mathit{nil}$\;
\end{algorithm}

The tuner times kernels compiled for six occupancy targets on three
batches of synthetic problems and selects the one with the lowest
geometric mean time. Later planners from the same build reuse this
kernel on that GPU for similar obstacle counts.

\begin{figure}[!ht]
\centering
\pgfplotstableread[row sep=\\]{
  target  fetch   spheres  bars     ceiling  table  \\
  3       948167  5755106  1355582  222551   433028 \\
  4       982878  5901014  1449372  234022   473015 \\
  5       945555  5584344  1382137  224079   464742 \\
  6       872988  4547184  1052076  200845   440318 \\
  7       831270  3561574   772327  160555   414407 \\
  8       795053  2225328   504504  105689   397424 \\
}\nvoccupancy
\pgfplotstableread[row sep=\\]{
  target  fetch   spheres  bars    ceiling  table  \\
  4       846997  2988286  796177  149956   260328 \\
  6       845819  2986401  790763  149713   261509 \\
  8       891731  2993189  820087  151010   265365 \\
  9       914197  3082093  834891  154997   270295 \\
  10      893613  3075820  842310  153759   250899 \\
  12      823927  2920930  818045  149846   218577 \\
}\amdoccupancy
\newcommand{\occupancycurve}[6]{%
  \pgfplotstablesort[sort key=#2,sort cmp={float >}]\rankedrates{#1}%
  \pgfplotstablegetelem{0}{#2}\of\rankedrates%
  \edef\peakrate{\pgfplotsretval}%
  \addplot[#3,line width=0.9pt,mark=#4,mark size=2.2pt,
    mark options={fill=white,line width=0.85pt,#5}]
    table[x=target,y expr={\thisrow{#2}/\peakrate}]{#1};
  \addplot[#3,only marks,mark=#4,mark size=3.35pt,
    restrict x to domain=#6:#6,filter discard warning=false,
    mark options={fill=#3,line width=0.85pt,#5}]
    table[x=target,y expr={\thisrow{#2}/\peakrate}]{#1};}
\newcommand{\occupancyrow}[4][]{%
  \nextgroupplot[xmin=2.5,xmax=8.5,xtick={3,...,8},
    ymin=0.295,ymax=1.075,ytick={0.4,0.7,1.0}]
  \occupancycurve{\nvoccupancy}{#2}{nvdark}{#3}{#1}{#4}
  \nextgroupplot[xmin=3.3,xmax=12.7,xtick={4,6,8,9,10,12},
    ymin=0.765,ymax=1.025,ytick={0.8,0.9,1.0}]
  \occupancycurve{\amdoccupancy}{#2}{amdred}{#3}{#1}{9}}
\begin{tikzpicture}
\begin{groupplot}[
  group style={group size=2 by 5,horizontal sep=24pt,vertical sep=9pt,
    x descriptions at=edge bottom},
  scale only axis,width=80pt,height=54pt,
  axis lines*=left,tick align=outside,major tick length=2pt,
  tick label style={font=\footnotesize},
  yticklabel style={/pgf/number format/.cd,fixed,fixed zerofill,precision=1},
  grid=major,x grid style={black!10},y grid style={black!22}]
  \occupancyrow{fetch}{triangle*}{4}
  \occupancyrow{spheres}{*}{3}
  \occupancyrow[rotate=180]{bars}{triangle*}{4}
  \occupancyrow[xscale=1.2]{ceiling}{diamond*}{4}
  \occupancyrow{table}{square*}{4}
\end{groupplot}
\node[above=2pt,font=\footnotesize\bfseries,text=nvdark]
  at (group c1r1.north) {RTX 5090};
\node[above=2pt,font=\footnotesize\bfseries,text=amdred]
  at (group c2r1.north) {RX 9070 XT};
\tikzset{problem/.style={anchor=east,align=right,font=\footnotesize,xshift=-20pt}}
\node[problem] at (group c1r1.west) {Fetch};
\node[problem] at (group c1r2.west) {Panda\\spheres};
\node[problem] at (group c1r3.west) {Dual bars};
\node[problem] at (group c1r4.west) {Dual bars\\with ceiling};
\node[problem] at (group c1r5.west) {Fetch table};
\node[below=13pt,font=\footnotesize]
  at ($(group c1r5.south)!0.5!(group c2r5.south)$) {Minimum occupancy target};
\end{tikzpicture}
\caption{Median throughput normalized to the best value (1.0) for each
GPU and problem set. The right column magnifies vertical differences
threefold. Large filled markers show the most frequent choice in five
autotuning runs.}
\label{fig:occupancy}
\end{figure}
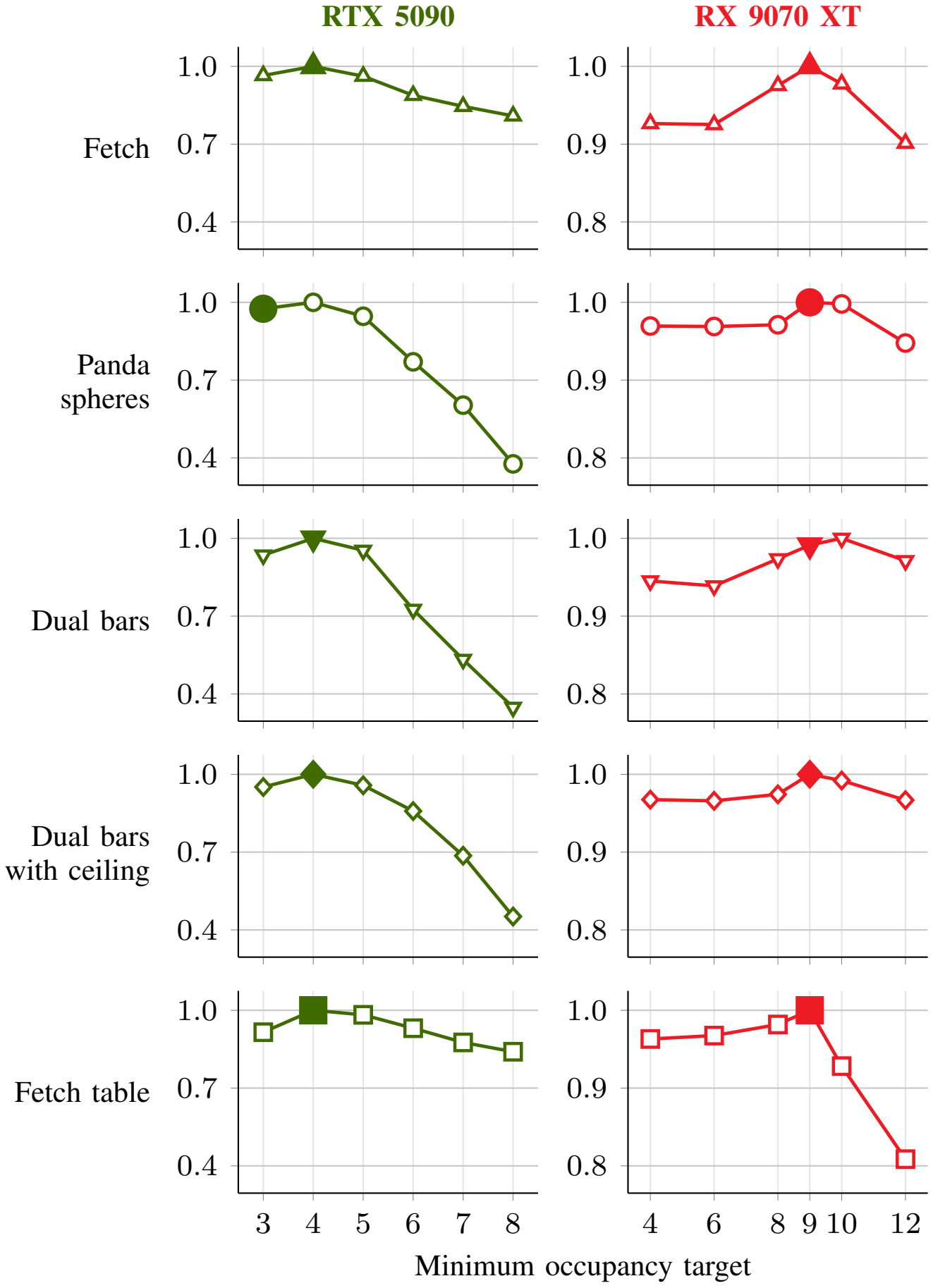

To test this heuristic, we compared its choices with a full sweep
(Fig.~\ref{fig:occupancy}). The target's effect on throughput depended
on both the GPU and the problem set. On an RTX~5090, lowering it from 8
to 4 raised throughput 2.21--2.87$\times$ on the three Panda sets but
only 1.19--1.24$\times$ on the two Fetch sets. On an RX~9070~XT, raising
it from 9 to 12 reduced throughput by 19\% on the Fetch table set but
only 2\% on the dual bars set. In every case, the tuner's most frequent
choice in five runs came within 2.5\% of the best throughput. Fixed
targets of 4 on the RTX~5090 and 9 on the RX~9070~XT would also be
near-optimal here, but other robots and scenes remain untested.

\section{Evaluation}
\label{sec:eval}

\subsection{Setup}

\textbf{Problem sets.} The five sets in Fig.~\ref{fig:problems} use VAMP's
Fetch (8 DoF, 111 spheres, 48 self-collision link pairs) and Panda
(7 DoF, 59 spheres, 21 pairs) models.

Each \emph{diverse-scene} set comprises 1,024 problems with one to eight
obstacles per scene. Fetch scenes contain boxes, spheres and cylinders on a
ground plane. Panda scenes contain spheres that block the straight path to
the goal. We repeat each problem 1,024 times with the same seed, shuffle
the 1,048,576 queries and submit them in one batch.

In the three \emph{single-problem} sets, Panda moves past two vertical bars
with or without a ceiling at 1\,m, and Fetch reaches over a table from a
tucked pose. For each problem, \tenkai{} runs 1,048,576 searches with
different seeds and VAMP runs 16,384.

\textbf{Planner settings.} Both RRT-Connect variants use step size 1.0,
L2 edge resolution 0.02 and limits of 8,192 nodes and 8,192 rounds.
Neither uses goal bias or shortcutting. We patch VAMP's robot models to
match \tenkai{}'s collision semantics.

\tenkai{} samples uniformly. VAMP uses a Halton sequence. Only VAMP
tests the direct start--goal path first and uses a dynamic-domain
heuristic. After adding $q$ to tree~$A$, \tenkai{} grows tree~$B$ toward
$q$. VAMP grows $A$ from $q$ toward $B$.

\textbf{Metric.} All problems are feasible, so we measure throughput in
paths found per second. We time each batch at the Python API, including
input, result and path transfers but excluding compilation. We report the
median of three timed batches after one warm-up batch.

\textbf{Hardware.} We ran \tenkai{} v0.4.1 with 8,192 workers on each GPU.
We used CUDA~13.0 on an RTX~4090 and an RTX~5090 rented through Runpod
and HIP~7.16 on a local Radeon RX~9070~XT. We ran VAMP~0.6.4 on one
thread of a Ryzen~9~9900X.

\begin{table}[!b]
\centering
\caption{Throughput of \tenkai{} relative to single-threaded VAMP}
\label{tab:ratios}
\begin{tabular*}{\columnwidth}{@{\extracolsep{\fill}}lrrr@{}}
\toprule
Problem set & RTX~4090 & RX~9070~XT & RTX~5090 \\
\midrule
Fetch (diverse scenes)   &  46.2$\times$ &  93.5$\times$ &  99.7$\times$ \\
Panda (diverse scenes)   & 235.4$\times$ & 209.0$\times$ & 384.6$\times$ \\
\midrule
panda\_dual\_bars        & 263.9$\times$ & 261.4$\times$ & 463.4$\times$ \\
panda\_ceiled\_dual\_bars & 194.2$\times$ & 244.0$\times$ & 391.9$\times$ \\
fetch\_table             & 166.0$\times$ & 154.5$\times$ & 304.3$\times$ \\
\bottomrule
\end{tabular*}
\end{table}

\subsection{Results}

Across the three GPUs, \tenkai{} achieves 46.2--384.6$\times$ the throughput
of single-threaded VAMP on the diverse-scene sets and 154.5--463.4$\times$
on the single-problem sets (Fig.~\ref{fig:speedup}, Table~\ref{tab:ratios}).

\section{Conclusion}

On large batches, a single consumer GPU running \tenkai{} achieved
46--463$\times$ the throughput of single-threaded VAMP~\cite{thomason2024vamp}.
This result is striking for two reasons.

First, RRT-Connect grows its trees sequentially, and search times vary widely.
With one query per warp, thousands of searches can run in parallel,
each at its own pace.

Second, early exits in collision checking might limit GPU speedups.
VAMP checks eight configurations at a time with AVX2. On NVIDIA and AMD
RDNA~4 GPUs, \tenkai{} checks 32 at once, one per warp lane.
This can trigger checks that VAMP would skip after detecting a collision.
Even so, \tenkai{} achieved high throughput on both platforms.

\bibliographystyle{IEEEtran}
\bibliography{refs}

\onecolumn
\appendix[Revision History]

\textbf{v2.} We reran all five benchmarks with \tenkai{} v0.4.1.
Across the 15 combinations of GPU and problem set, \tenkai{} achieved
1.4--3.5$\times$ the throughput reported for v0.2.0 in v1
(geometric mean $2.05\times$).

We kept VAMP at version~0.6.4 and corrected its timings to exclude the cost
of advancing the Halton sequence to each seed's starting position.
Across the five problem sets, the corrected VAMP throughput was
1.04--1.24$\times$ that reported in v1 (geometric mean $1.11\times$).

We also added Section~\ref{sec:autotuning}, which explains how \tenkai{}
uses synthetic planning problems to select an occupancy target for the
search kernel. We evaluated the tuner's choices by benchmarking all six
targets on the RTX~5090 and RX~9070~XT.

\end{document}